\documentclass[letterpaper]{article} 
\usepackage{aaai2027}  
\usepackage[hyphens]{url}  
\usepackage{graphicx} 
\usepackage{natbib}  
\usepackage{caption} 
\usepackage{algorithm}
\usepackage{algorithmic}

\usepackage{newfloat}
\usepackage{listings}
\DeclareCaptionStyle{ruled}{labelfont=normalfont,labelsep=colon,strut=off} 
\floatstyle{ruled}
\newfloat{listing}{tb}{lst}{}
\floatname{listing}{Listing}

\usepackage{booktabs}
\usepackage{makecell}
\usepackage{amssymb}
\usepackage{amsmath}
\usepackage{multirow}
\title{Breaking the Feedback Loop: \\Counterfactual Dual Reallocation for Multimodal Imbalanced Learning}
\author{
	Siqi Lu\textsuperscript{\rm 1},
	Yongbin Zheng\textsuperscript{\rm 1}\corresponding,
	Jianhang Yao\textsuperscript{\rm 1},
	Wanying Xu\textsuperscript{\rm 1},\\
	Jiansong Yang\textsuperscript{\rm 1},
	Yanhong Sheng\textsuperscript{\rm 2},
	Shengjian Bai\textsuperscript{\rm 1}
}

\affiliations{
	\textsuperscript{\rm 1}National University of Defense Technology\\
	\textsuperscript{\rm 2}Changsha University of Science and Technology\\
	lusiqi9803@163.com, zybnudt@nudt.edu.cn,  yaojianhang0422@163.com, 
	wanying\_xu@nudt.edu.cn, yangjiansong22@nudt.edu.cn, shengyanhong20@163.com, baishengjian@nudt.edu.cn
}

\begin{document}

\maketitle

\begin{abstract}
Multimodal imbalanced learning aims to prevent multimodal models from over-relying on a subset of modalities and under-exploiting complementary evidence. Existing methods primarily mitigate modality competition by regulating encoder optimization, overlooking the role of the decision layer in allocating classwise evidence and returning supervision to modality encoders. In this paper, we identify an imbalance-reinforcing feedback loop: unequal modality learning biases classwise decision allocation, which in turn determines the supervision returned to each modality, reinforcing the imbalance. Encoder-side modulation can rebalance encoder optimization, yet it cannot directly intervene in the decision layer that determines the supervision returned to each modality. To interrupt this feedback loop, we propose Counterfactual Dual Reallocation (CDR), a dual-sided optimization framework. On the encoder side, CDR preserves modality-specific supervision through counterfactual residual transport. On the decision side, CDR reallocates classwise decision updates according to counterfactual modality evidence, with detached evidence accumulated over each epoch to provide reliable guidance despite sparse class observations within individual mini-batches. CDR introduces no additional trainable parameters or inference overhead while consistently improving both multimodal performance and robustness across multiple benchmarks, fusion architectures, and controlled settings.
\end{abstract}

\begin{links}
    \link{Code}{https://github.com/a6103121/CDR}
\end{links}

\section{Introduction}

Multimodal learning integrates complementary information from heterogeneous data sources to learn more discriminative and robust representations \cite{driver1}. Owing to the inherent complementarity of different modalities in semantic content and structural characteristics, multimodal learning has become a fundamental paradigm for complex scene understanding \cite{AutoDrive2,med1}.

Unfortunately, vanilla joint training does not always yield effective cross-modal collaboration \cite{MC,LFM}. Modalities often differ in information density and optimization difficulty. As a result, they contribute unequally during joint optimization. The modality that reduces the joint loss more rapidly gradually dominates subsequent optimization, while the remaining modalities receive progressively weaker supervision despite containing complementary evidence. This winner-takes-all behavior, referred to as modality competition \cite{MC,OGM}, prevents multimodal models from fully exploiting complementary information and can even make joint training inferior to carefully optimized unimodal models.

Existing studies mitigate modality competition through gradient modulation \cite{OGM,AGM}, multi-objective optimization \cite{ARL,DGL}, or feature processing \cite{MMCos,OPM}. Although these approaches intervene at different stages of training, they primarily regulate how modality-specific representations are learned and balanced within the encoders. This encoder-centered perspective is well motivated, since each encoder must acquire sufficiently discriminative representations before effective multimodal fusion becomes possible. However, it leaves a complementary question largely unexplored: \textbf{does the decision layer allocate the learned evidence from different modalities appropriately?}

Recent studies have begun to explore this direction. AUG \cite{AUG} enhances weaker modalities through sustained boosting and adaptive decision-layer assignment, while another study \cite{cls1} directly documents systematic imbalance in decision-layer weights. These studies demonstrate that decision allocation itself can become systematically imbalanced, but leave unanswered how it shapes the supervision returned to encoders and, in turn, influences subsequent optimization. This raises a more fundamental question: \textbf{how do modality learning and decision allocation co-evolve during joint training?}

\begin{figure*}[t]
	\centering
	\includegraphics[width=0.9\textwidth]{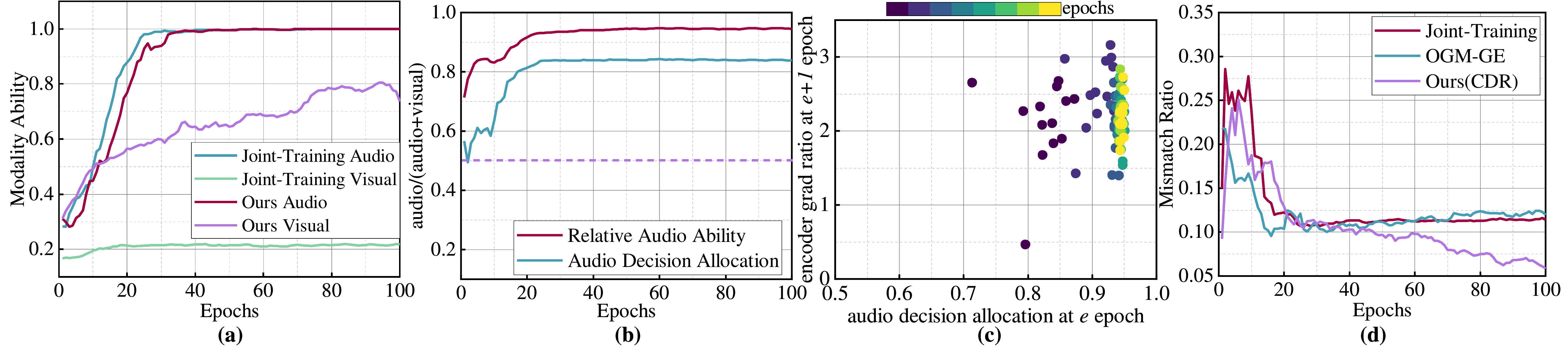} 
	\caption{Empirical evidence for the imbalance-reinforcing feedback loop between modality learning and decision allocation on CREMA-D. (a) Counterfactual true-class ability under joint training and CDR. (b) Relative audio ability versus audio decision allocation. (c) Decision allocation at epoch $e$ versus encoder-gradient ratio at epoch $e+1$. (d) Evidence-allocation mismatch under joint training, OGM-GE (representative work on encoder modulation), and CDR. \label{f1}}	
\end{figure*}

To answer these questions, we conduct a series of diagnostic experiments to examine the interaction between learning and allocation. As shown in Fig. \ref{f1}, two observations emerge:

\textbf{(1) Modality learning and decision allocation form an imbalance-reinforcing feedback loop.} As shown in Fig.~\ref{f1}(a)--(b), the dominant modality progressively acquires stronger discriminative ability, while the decision layer gradually develops its own modality-biased allocation state. Rather than simply reflecting the current modality evidence, this accumulated decision state increasingly governs how learned evidence is allocated. Fig.~\ref{f1}(c) further shows that modality-skewed decision allocation at epoch $e$ is consistently followed by similarly skewed encoder supervision at epoch $e+1$, indicating that the accumulated decision state actively shapes subsequent optimization.

\textbf{(2) Encoder-side gradient modulation alone cannot fully interrupt this feedback loop.} As shown in Fig.~\ref{f1}(d), although OGM-GE rapidly reduces the early evidence-allocation mismatch, the mismatch subsequently rebounds without explicit correction of the accumulated decision allocation. The feedback loop remains active, allowing modality imbalance to persist throughout later training.

These observations motivate an intervention that simultaneously preserves modality-specific learning and directly reallocates decision-layer updates. In this paper, we propose Counterfactual Dual Reallocation (CDR), which intervenes on both sides of the imbalance-reinforcing feedback loop under a unified counterfactual formulation. On the encoder side, CDR transports discriminative and joint-consistency residuals extracted from counterfactual predictions to preserve modality-specific supervision, preventing the dominant modality from overwhelming weaker modalities as the joint prediction becomes confident. On the decision side, CDR constructs a stable epoch-level evidence estimate by accumulating true-class counterfactual evidence across each training epoch. This frozen estimate is then compared with the current decision-layer allocation to estimate a signed classwise mismatch, which is used to reallocate modality-specific decision-layer updates. By preserving encoder supervision and correcting decision allocation, CDR weakens the self-reinforcement of modality competition without introducing additional trainable parameters or inference overhead.

The main contributions of this paper are as follows:

\textbf{1)} We identify and validate an imbalance-reinforcing feedback loop between modality learning and decision allocation. We further show that encoder gradient modulation alone cannot directly correct the decision state responsible for returning unequal supervision to modality encoders.

\textbf{2)} We propose CDR, a dual-sided optimization framework that interrupts this feedback loop by jointly preserving modality-specific learning and reallocating decision-layer updates, with stable epoch-level evidence estimation for reliable decision guidance.

\textbf{3)} Experiments on diverse multimodal benchmarks and fusion architectures demonstrate that CDR consistently improves both performance and robustness without introducing additional trainable parameters or inference overhead.

\section{Preliminaries}
\label{sec:preliminaries}

\subsection{Problem Formulation}

Without loss of generality, we consider two modalities, denoted by $m_1$ and $m_2$. Given $\mathcal{D}=\{(x_i^{m_1},x_i^{m_2},y_i)\}_{i=1}^{N}$ with $y_i\in\{1,\ldots,K\}$, each modality $m\in\mathcal M=\{m_1,m_2\}$ is encoded as $h_i^m=\varphi_m(x_i^m;\theta_m)\in \mathbb{R}^d$. A fusion operator $\mathcal F$ and decision layer $\phi$ then produce $z_i=\phi(\mathcal F(h_i^{m_1},h_i^{m_2});W)\in \mathbb{R}^K$. Bias terms are omitted from the notation for clarity.

Following previous studies \cite{MMPareto,AMSS,OPM}, we use concatenation to expose the coupling between modality encoders and the decision layer. The logits become $z_i=W_{m_1}h_i^{m_1}+W_{m_2}h_i^{m_2}$, where $W=[W_{m_1},W_{m_2}]$ and $W_m\in\mathbb{R}^{K\times d}$.

For a mini-batch of size $B$, let $H_m=[h_1^m,\ldots,h_B^m]^\top\in\mathbb{R}^{B\times d}$. The batch logits and probabilities are $Z=H_{m_1}W_{m_1}^\top+H_{m_2}W_{m_2}^\top$ and $P=\text{Softmax}(Z)$, respectively. Given the one-hot labels $Y\in\{0,1\}^{B\times K}$, the model is optimized by the mean joint cross-entropy:
\begin{equation}
	\small
	\label{eq:joint_ce}
	\mathcal{L}_{\text{CE}}=-\frac1B\sum\nolimits_{j=1}^{B}\log P_{j,y_j}.
\end{equation}

\subsection{Structural Analysis of the Feedback Loop}

To understand how modality learning and decision allocation influence each other during optimization, we first analyze the gradient propagation through the shared decision layer.

For one sample, let $g_i=\nabla_{z_i}\ell_i=p_i-\mathbf y_i\in\mathbb{R}^K$, where $\mathbf y_i$ denotes the one-hot encoding of $y_i$, and let $J_{m,i}=\partial h_i^m/\partial\theta_m$. For either modality $m\in\{m_1,m_2\}$, the per-example gradients with respect to the modality-specific decision parameters and encoder parameters are given by
\begin{equation}
	\small
	\nabla_{W_m}\ell_i
	=
	g_i(h_i^m)^\top,
	\qquad
	\nabla_{\theta_m}\ell_i
	=
	J_{m,i}^\top W_m^\top g_i.
	\label{eq:coupling}
\end{equation}

Accordingly, the corresponding mini-batch gradients can be written as
\begin{equation}
	\small
	\begin{aligned}
		\nabla_{W_m}\mathcal L_{\mathrm{CE}}
		&=
		\frac{1}{B}(P-Y)^\top H_m,\\
		\nabla_{\theta_m}\mathcal L_{\mathrm{CE}}
		&=
		\frac{1}{B}
		\sum\nolimits_{i=1}^{B}
		J_{m,i}^\top W_m^\top
		(p_i-\mathbf y_i).
	\end{aligned}
	\label{eq:batch-coupling}
\end{equation}

These gradients reveal a bidirectional coupling between modality learning and decision allocation. The decision-layer update depends on the learned modality representations, whereas the encoder update is modulated by the current decision state through $W_m^\top g_i$. Consequently, modality learning influences how the shared decision layer evolves, while the decision state determines how prediction residuals are propagated back to the modality encoders. This bidirectional dependency provides the structural basis for the feedback mechanism studied in this paper. \textbf{Appendix B} derives sufficient conditions under which this coupling reinforces modality imbalance, while Sec.~\ref{sec:pilot} demonstrates that such reinforcement emerges during multimodal optimization.

\subsection{Limitations of Encoder-Only Intervention}

Previous gradient modulation studies \cite{OGM,AGM} primarily modify encoder optimization without directly modulating decision-layer updates. We abstract such methods as follows:
\begin{equation}
	\small
	\theta_m^{t+1}=\theta_m^t-\eta\,\mathcal T_m^t \left(\nabla_{\theta_m}\mathcal L_{\text{CE}}\right),
	\label{eq:encoder_modulation}
\end{equation}
where $\mathcal T_m^t$ denotes the modulation operator. Unless the method intervenes on the decision layer, its update remains:
\begin{equation}
	\small
	W_m^{t+1}=W_m^t-\eta\nabla_{W_m}\mathcal L_{\text{CE}}.
	\label{eq:unmodulated_decision}
\end{equation}

For a fixed mini-batch and pre-update model parameters at iteration $t$, encoder-only modulation changes the update of $\theta_m$ but leaves the simultaneous update of $W_m$ identical to that of standard joint training. Consequently, the current decision state continues to determine how the prediction residual is propagated back to each modality encoder through the term $W_m^\top g_i$ in Eq. \ref{eq:coupling}. Although the modified encoder can improve the learned representations, these improvements affect the decision layer only after they are reflected in subsequent optimization through Eq. \ref{eq:batch-coupling}. In other words, encoder-only intervention changes future representations rather than the current decision process.

\subsection{Diagnostic Study of the Feedback Loop}
\label{sec:pilot}

The structural analysis above establishes that modality learning and decision allocation are coupled through a shared optimization pathway. We next examine whether this pathway indeed manifests as an imbalance-reinforcing feedback loop during practical multimodal optimization. To this end, we conduct a series of controlled studies and monitor four diagnostics characterizing modality learning, decision allocation, returned encoder supervision, and the mismatch between modality evidence and decision allocation. Their definitions and details are provided in \textbf{Appendix D}. Figure \ref{f1} summarizes the resulting observations.

\textbf{(1) An imbalance-reinforcing feedback loop.} Fig. \ref{f1}(a) first reveals a pronounced learning asymmetry under vanilla joint training. The audio branch rapidly acquires highly discriminative evidence and approaches saturation, whereas the visual branch improves only during the early epochs and subsequently remains at a substantially lower level. Thus, a confident joint prediction does not imply that both modality encoders have learned sufficiently discriminative representations. This asymmetry further propagates to the shared decision layer. As shown in Fig. \ref{f1}(b), relative audio ability and audio decision allocation exhibit similar early trends, yet converge to clearly different levels. The decision layer therefore does not simply track the evidence currently supported by the two encoders; instead, it develops and preserves an audio-biased allocation state of its own. To examine how this state is coupled back to modality learning, we relate the audio allocation at epoch $e$ to the audio-to-visual encoder-gradient log ratio at epoch $e+1$. Fig. \ref{f1}(c) shows that more audio-skewed allocations are generally followed by more audio-skewed encoder supervision. Taken together, Figs. \ref{f1}(a)--(c) reveal an imbalance-reinforcing feedback loop in which modality learning shapes the decision state, and the accumulated decision state subsequently influences the supervision returned to the modality encoders.

\begin{figure*}[t]
	\centering
	\includegraphics[width=0.9\textwidth]{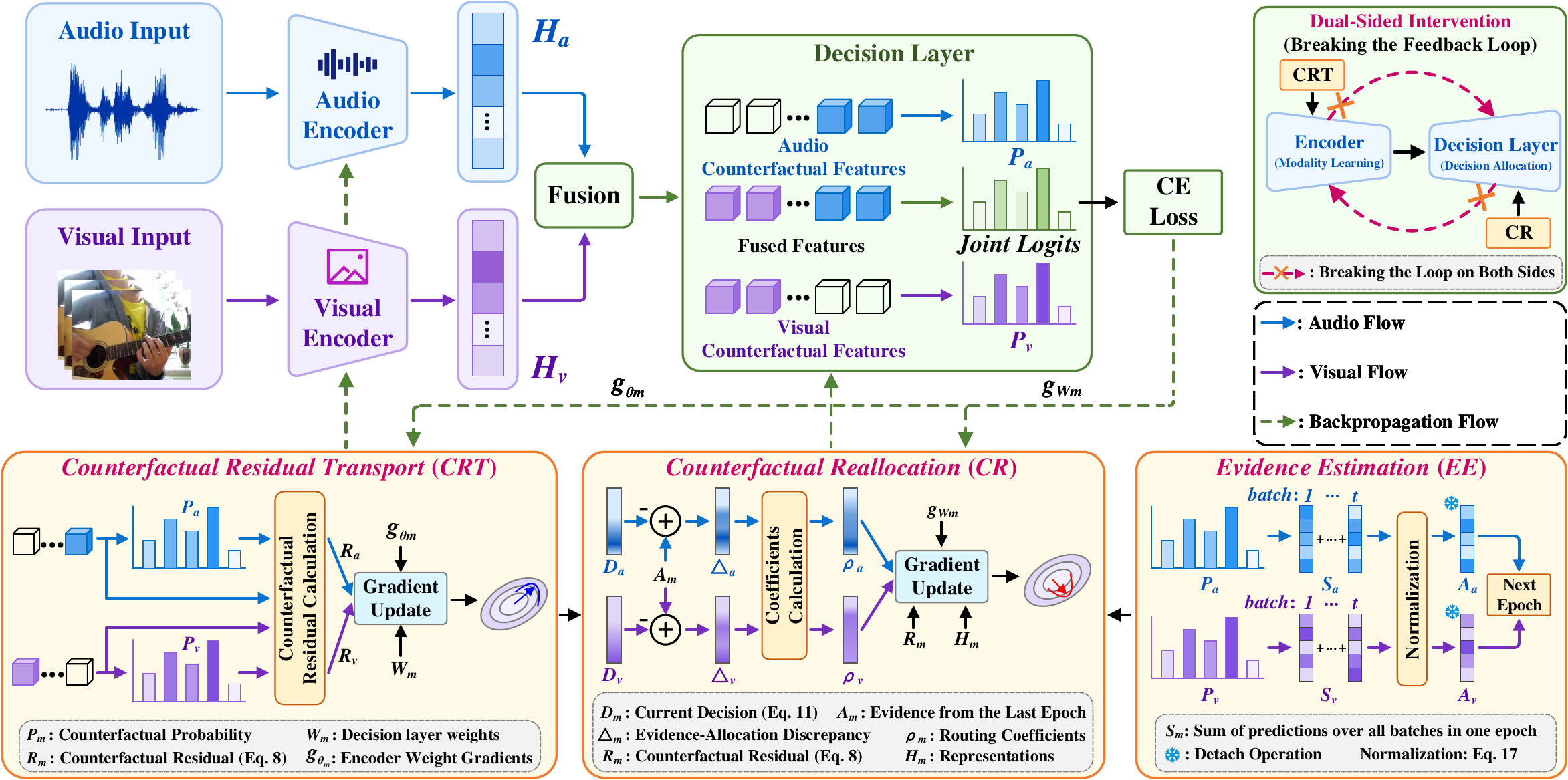} 
	\caption{Overview of CDR. The upper pipeline illustrates the overall optimization process under a shared decision layer, and the upper-right panel summarizes the proposed dual-sided intervention. The lower panels present CRT, CR, and EE. CRT preserves modality-specific supervision by transporting counterfactual residuals to the encoders, CR reallocates decision-layer updates according to classwise modality evidence, and EE provides stable evidence for CR by accumulating detached counterfactual predictions over one epoch.
	}
	\label{f2}
\end{figure*}

\textbf{(2) Encoder-side modulation is insufficient.} The above diagnosis suggests that correcting encoder gradients alone may not be sufficient once a biased allocation state has accumulated in the shared decision layer. We examine this issue in Fig. \ref{f1}(d) by comparing joint training, OGM-GE, and CDR using the same evidence-allocation mismatch. OGM-GE substantially changes the early optimization trajectory and temporarily reduces the mismatch, confirming that encoder gradient modulation can alleviate modality imbalance. However, the improvement is not sustained, and its mismatch gradually rebounds to a residual level close to that of joint training. This behavior exposes the intervention boundary of encoder-only methods: they modify the supervision used to optimize the modality encoders, but do not directly revise the allocation already stored in the shared decision layer.

In contrast, CDR intervenes on both sides of the coupled pathway by jointly rebalancing modality learning and reallocating decision-layer updates. As shown in Fig. \ref{f1}(a), the weaker visual modality continues to acquire increasingly discriminative representations, while the dominant audio modality maintains its high learning ability. Meanwhile, Fig.~\ref{f1}(d) shows an overall reduction in the evidence-allocation mismatch over the course of training. These results further support our diagnosis that modality learning and decision allocation are distinct yet coupled components of multimodal optimization. Interrupting the imbalance-reinforcing feedback loop requires coordinated intervention on both components rather than encoder optimization alone, motivating the dual-sided design of CDR. Additional visualization results can be found in \textbf{Appendix C}.

\section{Proposed Method}
\label{sec:method}

\subsection{Overview}
\label{sec:method_overview}

In order to break the imbalance-reinforcing feedback loop on both sides, we propose CDR, illustrated in Fig. \ref{f2}. CDR contains two complementary optimization strategies:

\textbf{Encoder-side Counterfactual Residual Transport (CRT)} preserves modality-specific supervision by evaluating counterfactual predictions under the original shared decision rule, without introducing auxiliary decision layers \cite{DGL}. The residuals remain informative even when the joint prediction becomes highly confident, preventing weaker modalities from prematurely ceasing to learn.

\textbf{Decision-side Counterfactual Reallocation (CR)} corrects the shared decision state. Classwise modality evidence is estimated from counterfactual predictions and accumulated over each training epoch to obtain stable evidence statistics. The frozen evidence from the previous epoch is then compared with the current decision allocation, and their discrepancy is used to reallocate modality-specific decision-layer updates to the evidence supported by each modality.

The two strategies operate jointly during training: residual transport preserves modality learning, while decision reallocation continually aligns classwise decision allocation with learned modality evidence. Both are optimization-only operations and are removed after training, introducing neither additional trainable parameters nor inference overhead. Algorithm \ref{alg:cdr} summarizes the complete optimization procedure.

\begin{algorithm}[t]
	\caption{Counterfactual Dual Reallocation (CDR)}
	\label{alg:cdr}
	\textbf{Input}: mini-batches from $\mathcal D$;
	encoders $\varphi_m$; $W_{m_1},W_{m_2}$;
	$E,T,\lambda,\alpha$
	\begin{algorithmic}[1]
		\STATE initialize $A_{m_1,k}^{(1)}=A_{m_2,k}^{(1)}=1/2$ for all $k$
		\FOR{epoch $e=1,\ldots,E$}
		\STATE initialize $S_{m,k}^{e,0}=0$ for both modalities and all classes
		\FOR{batch $t$ with samples $\{(x_i^{m_1},x_i^{m_2},y_i)\}_{i=1}^{B}$}
		\STATE compute $H_{m_1},H_{m_2},Z,P$ and $\mathcal L_{\rm CE}$ as in Sec.~2.1
		\STATE compute $Z_m$ by Eq.~\eqref{eq:masked} and obtain counterfactual probabilities
		\STATE update $S_{m,k}^{e,t}$ by Eq.~\eqref{eq:epoch_state}
		\STATE compute $R_m$ by Eq.~\eqref{eq:residual}
		\STATE compute $D_{m,k}$, $\Delta_k^{e,t}=A_{m_1,k}^{(e)}-D_{m_1,k}^{e,t}$, and $\rho_{m,k}$
		\STATE form $Q_{H_m}$ and $\widetilde Q_{W_m}$ by Eqs.~\eqref{eq:feature_vjp} and~\eqref{eq:decision_update}
		\STATE update $\theta_m$ and $W_m$ using the gradients in Eqs.~\eqref{eq:encoder_update} and~\eqref{eq:decision_update}
		\ENDFOR
		\STATE obtain frozen evidence $A^{(e+1)}$ using Eq.~\eqref{eq:ability}
		\ENDFOR
	\end{algorithmic}
\end{algorithm}

\subsection{Counterfactual Residual Transport}
\label{sec:counterfactual_transport}

Section \ref{sec:pilot} shows that the imbalance-reinforcing feedback loop progressively weakens the supervision returned to weaker modalities. Therefore, the first objective of CDR is to preserve modality-specific supervision throughout optimization while remaining compatible with the original multimodal decision rule.

Unlike methods that introduce auxiliary unimodal decision layers with independent decision boundaries \cite{boomda}, CDR derives counterfactual predictions directly under the deployed shared decision layer by masking the complementary modality \cite{DGL}:
\begin{equation}
	\label{eq:masked}
	\begin{aligned}
		Z_{m_1}&=\phi(\mathcal F(H_{m_1},0);W),\\
		Z_{m_2}&=\phi(\mathcal F(0,H_{m_2});W).
	\end{aligned}
\end{equation}

Each prediction answers a simple question: what decision would the deployed decision layer produce if only one modality were available? The zero representation serves only as an intervention that isolates the modality-specific contribution while preserving exactly the same decision layer parameters and decision boundary as the deployed multimodal model. 

The resulting counterfactual logits are transformed into temperature-scaled probability distributions for subsequent evidence estimation:
\begin{equation}
	\begin{aligned}
		P_m^{(T)} &= \text{Softmax}(Z_m/T),\\
		P^{(T)} &= \text{sg}\left(\text{Softmax}(Z/T)\right),
	\end{aligned}
\end{equation}
where $T$ is the temperature coefficient that controls the smoothness of the predicted distributions. The operator $\operatorname{sg}(\cdot)$ preserves its input during the forward pass while blocking gradient propagation during backpropagation, ensuring that the reference prediction participates only in evidence estimation. For simplicity, when $T=1$, we denote $P_m^{(T)}$ and $P^{(T)}$ by $P_m$ and $P$, respectively.

Counterfactual supervision preserves both modality-specific discrimination and semantic consistency with the deployed multimodal prediction. CDR therefore defines the counterfactual residual as:
\begin{equation}
	\label{eq:residual}
	R_m=\frac{P_m-Y}{B}
	+\lambda\frac{T(P_m^{(T)}-P^{(T)})}{B},
\end{equation}
where $\lambda$ is a hyperparameter that controls the strength of the consistency term. 

Eq. \ref{eq:residual} can continuously provide effective supervision for encoders of different modalities. CDR directly interprets this residual term as a cotangent vector and transports it to the feature space through a vector--Jacobian product:
\begin{equation}
	\label{eq:feature_vjp}
	Q_{H_m}=R_mW_m.
\end{equation}

The transported feature residual is incorporated into the ordinary encoder gradient. The resulting encoder gradient is:
\begin{equation}
	\label{eq:encoder_update}
	g_{\theta_m}^{\text{Final}}
	=g_{\theta_m}^{\text{CE}}
	+\alpha\sum\nolimits_iJ_{m,i}^\top(Q_{H_m})_{i,:}^\top,
\end{equation}
where $g_{\theta_m}^{\mathrm{CE}}=\nabla_{\theta_m}\mathcal L_{\mathrm{CE}}$ denotes the joint-training gradient with respect to the encoder parameters, and $\alpha\ge0$ controls transport strength. Unlike the supervision induced by joint training, the transported counterfactual residual remains modality-specific even after the multimodal prediction becomes highly confident. Consequently, informative supervision is continuously preserved for every encoder, preventing weaker modalities from being progressively suppressed. 

\subsection{Counterfactual Reallocation}
\label{sec:decision_reallocation}

While CRT preserves modality-specific supervision, it does not determine how the learned evidence is translated into decision allocation. The analysis in Sec. \ref{sec:pilot} motivates a decision-side intervention that continually corrects the accumulated decision state according to the current learned evidence.

To revise the decision state, CDR first estimates how the current decision layer allocates decision responsibility across modalities for every semantic class. Let $W_{m,k}\in\mathbb R^d$ denote the decision layer row corresponding to class $k$ and modality $m$. Following the decomposition in Sec. 2.1, the normalized allocation of class $k$ is defined as:
\begin{equation}
	\begin{aligned}
		D_{m_1,k}&=\frac{\|W_{m_1,k}\|_2}
		{\|W_{m_1,k}\|_2+\|W_{m_2,k}\|_2+\epsilon},\\
		D_{m_2,k}&=1-D_{m_1,k}.
	\end{aligned}
	\label{eq:block_readout}
\end{equation}
where $\epsilon>0$ is a small numerical constant. The resulting quantity $D_{m,k}\in[0,1]$ describes the proportion of the current decision rule assigned to modality $m$ for class $k$. Accordingly, $D_{m,k}$ represents the current classwise decision allocation maintained by the decision layer. The theoretical interpretation of this quantity can be found in \textbf{Appendix B}.

Ideally, the classwise decision allocation should reflect the evidence that each modality is actually able to provide. CDR therefore estimates modality evidence under the same shared decision layer using the counterfactual views introduced in Sec. \ref{sec:counterfactual_transport}. For each class $k$, let $\bar P_{m,k}$ denote the mean true-class confidence of modality $m$ over all training samples belonging to class $k$. The normalized evidence share is computed as:
\begin{equation}
	\label{eq:evidence_share}
	\begin{aligned}
		&A_{m_1,k}=\frac{\bar P_{m_1,k}}
		{\bar P_{m_1,k}+\bar P_{m_2,k}+\epsilon},\\
		&A_{m_2,k}=1-A_{m_1,k}.
	\end{aligned}
\end{equation}

In contrast to $D_{m,k}$, the normalized evidence share $A_{m,k}$ reflects the classwise evidence actually supported by each modality under the shared decision layer. Accordingly, $A_{m,k}$ can be regarded as the desired decision state implied by the learned representations, whereas $D_{m,k}$ represents the current decision state maintained by the decision layer. CDR continuously aligns the current decision allocation $D_{m,k}$ with the desired allocation implied by $A_{m,k}$, rather than enforcing equal allocation across modalities.

To continuously compare the desired and current decision states, CDR evaluates their discrepancy at every optimization step. The evidence-allocation discrepancy is then defined as:
\begin{equation}
	\label{eq:dominance}
	\Delta_k^{e,t}=A_{m_1,k}^{(e)}-D_{m_1,k}^{e,t},
\end{equation}
where $e$ denotes the current training epoch and $t$ is the mini-batch index within epoch $e$. A positive $\Delta_k^{e,t}$ indicates that the current decision layer underestimates the decision responsibility that should be assigned to modality $m_1$. 

Furthermore, the discrepancy is converted into complementary routing coefficients that determine how strongly each modality-specific decision layer partition should be updated:
\begin{equation}
	\label{eq:decision_scale}
	\rho_{m_1,k}=1+\Delta_k^{e,t},\qquad
	\rho_{m_2,k}=1-\Delta_k^{e,t}.
\end{equation}

These routing coefficients operate at the class level rather than the sample level, thereby reallocating modality-specific decision layer updates without changing which training samples contribute to the optimization:
\begin{equation}
	\label{eq:decision_update}
	\begin{aligned}
		&g_{W_m}^{\text{Final}}
		=g_{W_m}^{\text{CE}}
		+\alpha\widetilde Q_{W_m},\\
		&\widetilde Q_{W_m}
		=\text{diag}(\rho_m)R_m^\top H_m,
	\end{aligned}
\end{equation}
where $g_{W_m}^{\text{CE}}$ is the joint-training gradient with respect to the decision layer parameters, and $\text{diag}(\rho_m)$ denotes the diagonal matrix constructed from the routing coefficient vector $\rho_m$. Consequently, the shared decision layer progressively evolves toward the evidence learned by the modality encoders instead of repeatedly reinforcing its historical allocation bias.

\textbf{Evidence Estimation (EE).} Although Eq. \ref{eq:evidence_share} defines the desired decision allocation, obtaining reliable classwise evidence $A_{m,k}$ during optimization remains challenging. Estimating $A_{m,k}$ from individual mini-batches suffers from high variance because each semantic class is represented by only a few samples, especially when the number of classes is large relative to the batch size. Conversely, recomputing classwise evidence over the entire training set after every optimization step incurs prohibitive computational cost.

To obtain stable evidence efficiently, CDR decouples evidence estimation from decision intervention across training epochs. During epoch $e$, let $S_{m,k}^{e,t}$ denote the detached true-class confidence accumulated for modality $m$ and class $k$ after the first $t$ mini-batches, where $S_{m,k}^{e,0}=0$, and let $\mathcal I_k^{e,t}=\{i:y_i=k\}$ denotes the indices of samples of class $k$ in the current mini-batch. The accumulator is updated as:
\begin{equation}
	\label{eq:epoch_state}
	S_{m,k}^{e,t}
	=
	S_{m,k}^{e,t-1}
	+
	\sum\nolimits_{i\in\mathcal I_k^{e,t}}
	P_m(i,k).
\end{equation}

After epoch $e$, the accumulated evidence is normalized to construct the frozen evidence state used throughout epoch $e+1$:
\begin{equation}
	\label{eq:ability}
	\begin{aligned}
		A_{m_1,k}^{(e+1)}
		&=
		\operatorname{sg}
		\left(
		\frac{S_{m_1,k}^{e,T_e}}
		{S_{m_1,k}^{e,T_e}
			+
			S_{m_2,k}^{e,T_e}
			+
			\epsilon}
		\right),\\
		A_{m_2,k}^{(e+1)}
		&=
		1-A_{m_1,k}^{(e+1)}.
	\end{aligned}
\end{equation}

The first epoch initializes $A_{m_1,k}^{(1)}=A_{m_2,k}^{(1)}=0.5$. During epoch $e$, the frozen evidence $A^{(e)}$ guides all decision updates, while a separate accumulator constructs $A^{(e+1)}$. Consequently, decision reallocation is driven by stable epoch-level evidence instead of noisy mini-batch statistics without requiring repeated dataset-level recomputation. The validity of EE is discussed in \textbf{Appendix B}.

\subsection{Comparison with Previous Studies}
CDR differs from existing methods in both its intervention target and optimization objective. Encoder-oriented methods, such as OGM \cite{OGM} and AGM \cite{AGM}, improve representation learning through gradient regulation, modality-specific supervision, or alternating optimization, whereas CDR jointly optimizes encoder learning and classwise decision allocation. Although AUG \cite{AUG} is motivated by decision-layer imbalance, its optimization is still applied to the modality encoders. Unlike the method in \cite{cls1}, which analyzes decision-layer imbalance and proposes adaptive weighting, CDR explicitly optimizes decision allocation by aligning it with counterfactual modality evidence. Consequently, CDR provides a unified optimization framework that simultaneously addresses imbalance in both the encoders and the shared decision layer.

\begin{table}[!t]
	
	\centering
	\setlength{\tabcolsep}{1.3mm}{ 
		\begin{tabular}{l|c|c|c}
			\toprule
			\textbf{Methods}&\textbf{CREMA-D}&\textbf{AVE}&\textbf{KS}\\
			\midrule

			Joint-Training&62.90&67.16&67.48\\
			OGM-GE (CVPR, 2022)&69.35&67.91&67.67\\
			D\&R (ECCV, 2024)&75.54&68.81&69.10\\
			ReconBoost (ICML, 2024)&74.43&72.14&74.13\\
			InfoReg (CVPR, 2025)&70.97&69.65&73.97\\
			DGL (ICCV, 2025)&\textbf{\textit{76.08}}&\textbf{\textit{72.39}}&\textbf{\textit{74.83}}\\
			ARL (ICCV, 2025)&75.12&72.14&74.53\\
			Ours&\textbf{80.78}&\textbf{74.13}&\textbf{78.57}\\
			\bottomrule
		\end{tabular}
		\caption{Comparison of different methods across various datasets. Joint-Training refers to the baseline multimodal learning model. The {{\textbf{best}}} and {{\textbf{\textit{second-best}}}} scores are highlighted in {{\textbf{bold}}} and {{\textit{\textbf{italics}}}}, respectively.\label{tab:other_methods1}}
	}
\end{table}

\section{Experiments}
\label{sec:4}
\subsection{Experimental Settings}
\label{sec:4.1}

\textbf{Datasets.} We evaluate CDR on six multimodal benchmarks covering diverse modality combinations: CREMA-D \cite{CREMAD}, AVE \cite{AVE}, and Kinetics-Sounds (KS) \cite{KS} for audio-visual learning; UCF-101 \cite{UCF101} for optical flow and RGB video; UPMC FOOD-101 \cite{food} for vision-language learning; and CMU-MOSI \cite{MOSI} for audio-visual-language learning. Following prior works \cite{ARL,DGL}, UCF-101 and FOOD-101 are used to evaluate scalability on large-scale datasets, while CMU-MOSI verifies the applicability of CDR to multimodal scenarios with more than two modalities. We report classification accuracy for all datasets.

\textbf{Implementation details.} Unless otherwise specified, all models are trained using SGD with a momentum of 0.9, an initial learning rate of 0.002, and a mini-batch size of 64. The learning rate is decayed by a factor of 0.1 every 70 epochs. ResNet-18 is adopted as the visual backbone following prior work \cite{OPM}. For FOOD-101, we use a ViT-based visual encoder together with a BERT-based text encoder. For CMU-MOSI, we use a BERT-based text encoder. All baseline methods are retrained under the same training protocol for fair comparison. All experiments are conducted on a single NVIDIA RTX 4090 GPU. Please refer to \textbf{Appendix D} for additional details on the datasets and implementation.

\subsection{Comparison on Multimodal Tasks}
\label{sec:4.3}
\textbf{Comparison baselines.} We compare CDR with recent SOTA methods, including OGM-GE \cite{OGM}, D\&R \cite{DR}, ReconBoost \cite{Reconboost}, InfoReg \cite{InfoReg}, DGL \cite{DGL}, and ARL \cite{ARL}. 

\textbf{Comparison with SOTA methods.} As shown in Table~\ref{tab:other_methods1}, CDR consistently achieves the best performance on all three benchmarks. Compared with the strongest competing methods, CDR improves the accuracy by 4.70, 1.74, and 3.74 percentage points on CREMA-D, AVE, and KS, respectively. The consistent improvements suggest that jointly optimizing modality representations and classwise decision allocation is more effective than existing methods that intervene on only one side of multimodal learning.

\begin{table}[!t]
	
	\centering
	
	\begin{tabular}{l|c|c|c}
		\toprule
		\textbf{Methods}&\textbf{UCF-101}&\textbf{FOOD-101}&\textbf{MOSI}\\
		\midrule
	
		Joint-Training&79.86&92.08&78.36\\
		OGM-GE&80.48&92.72&78.86\\

		D\&R &80.10&92.83&79.15\\

		ReconBoost&82.06&93.03&\textbf{\textit{79.30}}\\

		InfoReg&82.27&93.04&79.04\\
		DGL&81.60&93.14&78.57\\
		ARL&\textbf{\textit{83.69}}&\textbf{\textit{93.21}}&79.04\\

		Ours&\textbf{84.09}&\textbf{93.53}&\textbf{80.03}\\
		\bottomrule
	\end{tabular}
	\caption{Comparison of different methods across more challenging datasets.\label{tab:1}}
\end{table}

\textbf{Scalability to larger datasets and backbone architectures.} To further evaluate the scalability of CDR, we conduct experiments on the larger-scale UCF-101 and FOOD-101 benchmarks, which contain substantially more training samples and semantic categories than the datasets considered above. As shown in Table \ref{tab:1}, CDR consistently achieves the best performance on both benchmarks. Moreover, unlike the previous experiments that employ ResNet-based visual encoders, FOOD-101 adopts a Transformer-based backbone. These results demonstrate that CDR remains effective across datasets of different scales and backbone architectures.

\textbf{Extension to multimodal settings with more than two modalities.} Although the theoretical formulation in Sec. 3 is presented using two modalities for clarity, the proposed optimization naturally extends to scenarios with more than two modalities. We therefore evaluate CDR on the three-modality CMU-MOSI benchmark. As shown in Table \ref{tab:1}, CDR again achieves the best performance among all competing methods. This result indicates that the proposed dual-sided optimization is not limited to bimodal learning and remains effective in multimodal settings with more than two modalities.

\subsection{Ablation Study}
\label{sec:4.4}
We conduct comprehensive ablation studies. In addition to the experimental results reported here, we investigate training dynamics, parameter sensitivity, computational efficiency, robustness under both noisy-modality and missing-modality settings, diagnostic analyses, the rationale behind CR, and t-SNE visualization. Please refer to \textbf{Appendix C} for more detailed figures, tables, and comprehensive comparisons.

\textbf{Generalization across fusion architectures.} Although the derivation in Sec. 3 uses feature concatenation for illustration, CDR does not rely on any particular fusion architecture. Instead, it operates by preserving modality-specific supervision and reallocating decision-layer updates, making it compatible with different fusion mechanisms. We integrate CDR into three representative fusion strategies, namely Summation, FiLM \cite{FILM}, and BiGated \cite{gate} fusion. As shown in Table \ref{tab:abl_fusion}, CDR consistently improves performance across all architectures on both CREMA-D and AVE, demonstrating its strong generalization ability.

\textbf{Contribution of each component.} We evaluate the contribution of the three optimization components in CDR, namely CRT, CR, and EE. The results are reported in Table~\ref{tab:abl_exp}. CRT alone consistently improves the baseline, increasing the accuracy from 62.90\% to 68.28\% on CREMA-D and from 67.16\% to 71.14\% on AVE, showing that preserving modality-specific supervision effectively improves representation learning. In contrast, CR alone slightly degrades performance, indicating that reliable decision reallocation depends on sufficiently discriminative modality representations. Combining CRT and CR achieves substantial gains on both datasets, demonstrating that encoder-side supervision preservation and decision-side reallocation are complementary. As an optional optimization module, EE further improves AVE from 72.14\% to 74.13\%, while introducing only a marginal decrease on CREMA-D. This suggests that epoch-level evidence accumulation is most beneficial when mini-batch evidence is relatively unstable, whereas its contribution becomes limited once online estimation is already sufficiently reliable. We discuss these limitations in \textbf{Appendix}.

\begin{table}[!t]
	
	\centering
	\setlength{\tabcolsep}{4mm}{ 
		\begin{tabular}{ccc|cc}
		\toprule
			\multicolumn{3}{c|}{\textbf{Component}} &
			\multirow{2}{*}{\textbf{CREMA-D}}&
			\multirow{2}{*}{\textbf{AVE}} \\
			CRT & CR & EE & &\\
			\midrule
			$\circ$ &$\circ$ & $\circ$ & 62.90 & 67.16\\
			$\bullet$ &$\circ$ & $\circ$ & 68.28 & 71.14\\
			$\circ$ &$\bullet$ & $\circ$ & 60.75 & 66.67\\
			$\bullet$ &$\bullet$ & $\circ$ & \textbf{81.32} & \textbf{\textit{72.14}}\\
			$\bullet$ &$\bullet$ & $\bullet$ & \textbf{\textit{80.78}} & \textbf{74.13}\\
			\bottomrule
		\end{tabular}
	}
	\caption{Ablation study of CDR components.\label{tab:abl_exp}}

\end{table}

\begin{table}[!t]
	
	\centering
	\setlength{\tabcolsep}{3mm}{ 
		\begin{tabular}{l|cc}
			\toprule
			\textbf{Strategies}&\textbf{CREMA-D}&\textbf{AVE}\\
			\midrule
			FiLM \cite{FILM}&64.11&67.16\\
			FiLM (+Ours)&73.52&71.14\\
			\midrule
			BiGated \cite{gate}&65.32&67.41\\
			BiGated (+Ours)&74.73&73.13\\
			\midrule
			Summation&61.69&67.91\\
			Summation (+Ours)&79.30&73.38\\
			\midrule
			Concatenation&62.90&67.16\\
			Concatenation (+Ours)&80.78&74.13\\
			\bottomrule
		\end{tabular}
	}
	\caption{Comparison of different fusion methods. \label{tab:abl_fusion}}
\end{table}

\section{Conclusion}
This paper revisits multimodal imbalance from the perspective of the interaction between modality learning and classwise decision allocation. We show that encoder-side optimization alone cannot directly revise the decision state responsible for returning modality-specific supervision, motivating a dual-sided intervention on the imbalance-reinforcing feedback loop. Based on this insight, CDR jointly preserves modality-specific learning through counterfactual residual transport and continuously aligns decision allocation with counterfactual modality evidence. As a training-only optimization strategy, CDR introduces neither additional trainable parameters nor inference overhead while consistently improving multimodal robustness across multiple benchmarks, fusion architectures, and controlled settings. More broadly, our findings suggest that explicitly modeling decision allocation provides a complementary optimization perspective beyond encoder-centric balancing, thereby offering new insights for understanding and mitigating optimization imbalance in multimodal learning. Further discussion and limitations of CDR are provided in \textbf{Appendix D}.

\bibliography{aaai2027}


\clearpage
\appendix

\twocolumn[
\begin{center}
	\vspace{5em}
	{\LARGE\bfseries
		Breaking the Feedback Loop:\\[0.5ex]
		Counterfactual Dual Reallocation for Multimodal Imbalanced Learning\par}
	
	\vspace{2em}
	
	{\LARGE\bfseries Appendix}
	\vspace{3em}
\end{center}
]
\section{Related Work}

With the rapid development of multimodal learning, modality imbalance has become a critical challenge that limits the full exploitation of complementary information across modalities \cite{MC,OGM,OPM}. Consequently, multimodal imbalanced learning has attracted increasing attention, with existing approaches mainly following two training paradigms.

\textbf{Joint-training methods} retain synchronized end-to-end optimization while modifying the optimization signals received by different modalities. Existing approaches mitigate modality imbalance through various mechanisms, including input processing \cite{dataremix,sharply,Midas}, gradient modulation \cite{OGM,AGM,DGL,RGM}, model pruning \cite{AMSS}, latent feature calibration \cite{OPM,PMR,InfoBridge,MMCos}, additional supervision \cite{ARL,MMPareto,loss1,loss2,loss3}, and label processing \cite{label1,boomda}. Despite their different implementations, most follow an evaluate-calibrate paradigm: they first estimate modality imbalance or learning status using auxiliary criteria (e.g., mutual information \cite{AMSS}, Shapley values \cite{sharply}, Fisher information \cite{InfoReg}, cluster purity \cite{DR}, or prediction confidence \cite{OGM,OPM}), and then use these estimates to guide balancing mechanisms that suppress dominant modalities or strengthen weaker ones.

Although effective, these methods primarily intervene in encoder optimization \cite{cls1}. Consequently, changes induced by encoder-side modulation influence the decision layer only through subsequent updates, while the current decision-layer update remains unmodulated. Even decision-layer-guided approaches \cite{AUG} mainly employ decision layers to diagnose imbalance or enhance branch-specific learning, rather than explicitly modeling how classwise decision allocation determines the supervision subsequently returned to each modality encoder. In contrast, our work treats modality learning and decision allocation as a coupled optimization process and explicitly intervenes on both sides of this interaction.

\textbf{Alternating-learning methods} alleviate direct modality competition by optimizing different modality branches in separate training stages \cite{MLA,Reconboost,UMT}. By decoupling modality updates, these methods naturally reduce gradient interference between dominant and weaker modalities, allowing each branch to be optimized under a less competitive learning process. Compared with joint-training approaches, alternating-learning methods focus primarily on scheduling optimization across modalities and exploiting complementary information accumulated over different stages.

However, this separation is achieved by restructuring the optimization procedure rather than explicitly modeling the interaction between modality learning and decision allocation. As a result, while alternating optimization effectively mitigates simultaneous competition, it does not directly characterize or regulate the classwise decision allocation maintained by the shared decision layer. Moreover, the staged optimization strategy generally introduces additional training overhead compared with joint training.

\section{Theoretical Analysis}
\label{app:theory}

This section clarifies the claims on which CDR relies. Unless stated otherwise, we follow the notation and two-modality concatenation model in Section \ref{sec:preliminaries}.

\subsection{Imbalance-Reinforcing Feedback Loop}
\label{app:theory_feedback}

For modality $m$, direct differentiation of the joint cross-entropy gives
\begin{align}
	\nabla_{W_m}\mathcal L_{\mathrm{CE}}
	&=
	\frac{1}{B}(P-Y)^\top H_m,
	\label{eq:app_feedback_classifier_grad}\\
	\nabla_{\theta_m}\mathcal L_{\mathrm{CE}}
	&=
	\frac{1}{B}\sum_{i=1}^{B}
	J_{m,i}^{\top}W_m^{\top}(p_i-\mathbf y_i),
	\label{eq:app_feedback_encoder_grad}
\end{align}
where $W_m$ is the modality-addressable block of the decision layer, $H_m$ collects the batch representations of modality $m$, and $J_{m,i}=\partial h_i^m/\partial\theta_m$ is the encoder Jacobian for sample $i$. Equation \ref{eq:app_feedback_classifier_grad} shows that modality representations shape the decision-layer update. Conversely, Eq. \ref{eq:app_feedback_encoder_grad} shows that the prediction residual is mapped through $W_m$ before reaching encoder $m$. The two identities establish bidirectional dependence.

We further discuss the characteristics of reinforcement. Let $u_t$ and $d_t$ be signed scalar coordinates that summarize modality-learning imbalance and decision-allocation imbalance at optimization step $t$. Their signs are chosen so that positive values favor the same reference modality. Consider a local equilibrium $(u^\ast,d^\ast)$ of the conditional mean training dynamics and define the deviations $\widetilde u_t=u_t-u^\ast$ and $\widetilde d_t=d_t-d^\ast$. If the mean dynamics are differentiable near this point, their first-order approximation is
\begin{equation}
	\mathbb E\!\left[
	\begin{bmatrix}
		\widetilde u_{t+1}\\
		\widetilde d_{t+1}
	\end{bmatrix}
	\middle|u_t,d_t
	\right]
	=
	\begin{bmatrix}
		1-a & b\\
		c & 1-e
	\end{bmatrix}
	\begin{bmatrix}
		\widetilde u_t\\
		\widetilde d_t
	\end{bmatrix}
	+o\!\left(
	\left\|
	\begin{bmatrix}
		\widetilde u_t\\
		\widetilde d_t
	\end{bmatrix}
	\right\|_2
	\right),
	\label{eq:app_feedback_linearization}
\end{equation}
where $a,e\geq0$ describe local self-correction, while $b$ measures how decision imbalance affects modality learning and $c$ measures the reverse effect. The larger eigenvalue of the linear part is
\begin{equation}
	\lambda_+
	=1-\frac{a+e}{2}
	+\frac{1}{2}\sqrt{(a-e)^2+4bc}.
	\label{eq:app_feedback_eigenvalue}
\end{equation}
When $b,c>0$, the two cross-effects favor the same modality, and the eigenvector associated with $\lambda_+$ has learning and decision imbalances with the same sign. Local amplification occurs when $\lambda_+>1$, equivalently $bc>ae$: the cross-gain must exceed self-correction. Diagnostic studies in Sec. 2 provide empirical evidence that the same-direction interaction occurs.

\subsection{Interpretation of the Decision-Allocation Proxy}
\label{app:theory_allocation}

CDR uses $D_{m,k}$, the normalized norm of the class-$k$ row $W_{m,k}$ in decision block $W_m$, to summarize how the decision parameters for class $k$ are distributed across modalities. This quantity measures parameter allocation. Its connection to prediction is most direct when modality representations have comparable scale.

Let $z_{m,k}=W_{m,k}h^m$ denote the contribution of modality $m$ to the class-$k$ logit. Assume that the class-conditional feature second moment satisfies
\begin{equation}
	\mathbb E[h^m(h^m)^\top\mid y=k]
	=
	\sigma^2 I_d
	\label{eq:app_isotropic_feature_moment}
\end{equation}
where $\sigma>0$ is a modality-independent feature scale. Under this scale-controlled condition,
\begin{equation}
	\sqrt{\mathbb E[z_{m,k}^2\mid y=k]}
	=
	\sigma\|W_{m,k}\|_2.
	\label{eq:app_block_norm_rms}
\end{equation}
Therefore, normalizing the block norms across modalities is equivalent to normalizing their root-mean-square class-logit contributions. This provides a conditional interpretation of $D_{m,k}$ as a low-cost proxy for decision allocation.

\subsection{Reliability of Epoch-Level Evidence}
\label{app:theory_ee}

Counterfactual reallocation uses the discrepancy between classwise evidence and current decision allocation. When a class appears only once or a few times in a mini-batch, its evidence estimate can be dominated by sampling noise and may even reverse the routing direction. EE addresses this estimation problem by accumulating class observations throughout epoch $e$ and using the completed, frozen statistic during epoch $e+1$.

Let $S_{m,k}^{e,T_e}$ be the completed accumulator from Eq. \ref{eq:epoch_state}, where $T_e$ is the number of mini-batches in epoch $e$. The frozen evidence used in epoch $e+1$ is
\begin{equation}
	\widehat A_{m,k}^{(e+1)}
	=
	\operatorname{sg}\!\left(
	\frac{S_{m,k}^{e,T_e}}
	{\sum_{r\in\mathcal M}S_{r,k}^{e,T_e}+\epsilon}
	\right).
	\label{eq:app_epoch_evidence}
\end{equation}
Because $S_{m,k}^{e,T_e}$ contains the true-class confidence of every observed class-$k$ example, the resulting share is independent of how these examples are partitioned across mini-batches and avoids per-batch missing-class estimates.

Fix a parameter state and let $A_{m,k}^{\star}$ be the evidence share obtained from its class-conditional mean prediction. Let $\rho_{m,k}^{\star}=1+A_{m,k}^{\star}-D_{m,k}$ be the corresponding routing coefficient and $\widehat\rho_{m,k}^{(e+1)}=1+\widehat A_{m,k}^{(e+1)}-D_{m,k}$ its epoch-based estimate. Further, let $G_{m,k}=(R_m^\top H_m)_{k,:}$ be the class-$k$ counterfactual decision update before routing, where $R_m$ is the composite discriminative and joint-consistency residual defined in Eq.~\eqref{eq:residual}. Holding $D_{m,k}$ and $G_{m,k}$ fixed,
\begin{equation}
	\left\|
	\widehat\rho_{m,k}^{(e+1)}G_{m,k}
	-\rho_{m,k}^{\star}G_{m,k}
	\right\|_2
	=
	\left|
	\widehat A_{m,k}^{(e+1)}-A_{m,k}^{\star}
	\right|
	\left\|G_{m,k}\right\|_2.
	\label{eq:app_routing_deviation}
\end{equation}

Since the routing coefficient is determined by the evidence-allocation discrepancy, inaccurate classwise evidence estimation can perturb decision reallocation. EE reduces such estimation variance by accumulating detached evidence over an epoch, providing more reliable guidance when individual mini-batches contain limited observations for certain classes. This stabilization, however, introduces temporal delay. The accumulated evidence is collected from evolving model states along the training trajectory, meaning that $\widehat A_{m,k}^{(e+1)}$ reflects historical evidence rather than the instantaneous evidence of the latest model state. Therefore, EE provides a trade-off between statistical reliability and responsiveness: it is beneficial when class observations within individual mini-batches are insufficient, especially for datasets with large label spaces, whereas online estimation may be preferable when class coverage is already dense and the additional delay outweighs the variance reduction.

\begin{figure*}[t]
	\centering
	\includegraphics[width=0.9\textwidth]{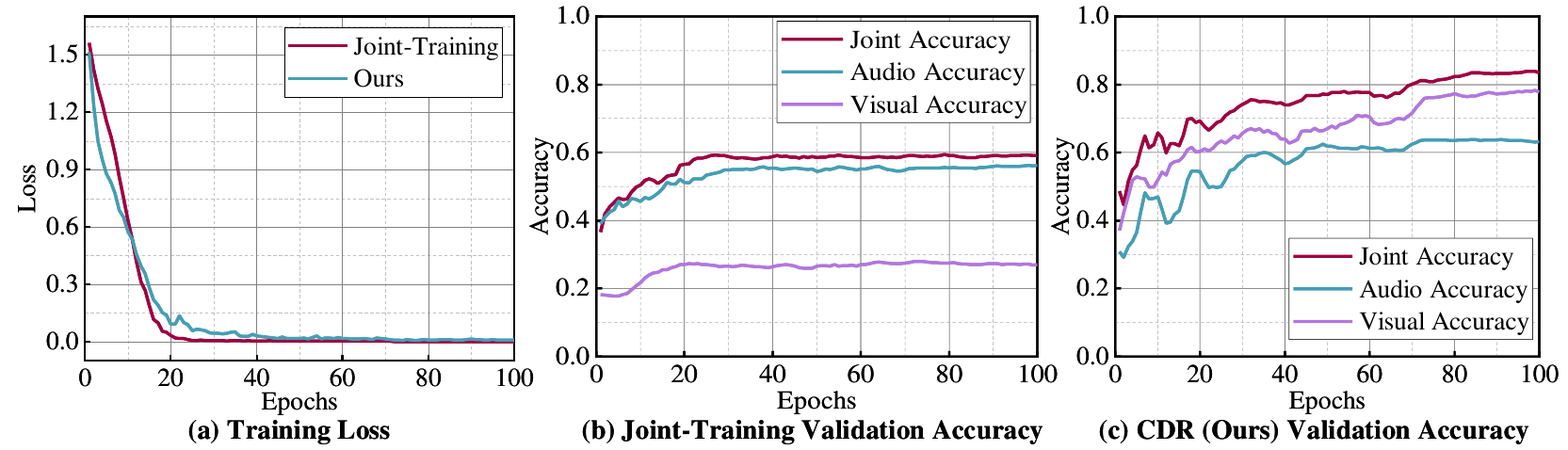}
	\caption{Optimization and validation-accuracy trajectories on CREMA-D.
		(a) Training loss under joint training and CDR.
		(b) Joint, audio-only, and visual-only validation accuracy under joint training.
		(c) The corresponding accuracies under CDR. }
	\label{fig:loss}
\end{figure*}

\subsection{Extension to More than Two Modalities}
\label{app:theory_multimodal}

Let $\mathcal M=\{m_1,\ldots,m_M\}$ denote a set of $M$ modalities. For each $m\in\mathcal M$, an isolated counterfactual view retains $H_m$ and sets the remaining modality feature blocks to zero before applying the shared decision layer. The resulting true-class confidence is accumulated by $S_{m,k}^{e,t}$ exactly as in Eq. \ref{eq:epoch_state}.

During epoch $e$, the frozen evidence state is obtained from the completed accumulators of epoch $e-1$, while the current decision allocation is evaluated at mini-batch $t$:
\begin{equation}
	\begin{aligned}
		A_{m,k}^{(e)}
		&=
		\operatorname{sg}\!\left(
		\frac{S_{m,k}^{e-1,T_{e-1}}}
		{\sum_{r\in\mathcal M}S_{r,k}^{e-1,T_{e-1}}+\epsilon}
		\right),\\
		D_{m,k}^{e,t}
		&=
		\frac{\|W_{m,k}^{e,t}\|_2}
		{\sum_{r\in\mathcal M}\|W_{r,k}^{e,t}\|_2+\epsilon},\\
		\rho_{m,k}^{e,t}
		&=
		1+A_{m,k}^{(e)}-D_{m,k}^{e,t},
	\end{aligned}
	\label{eq:app_multimodal_extension}
\end{equation}
where $T_{e-1}$ is the number of mini-batches in epoch $e-1$ and $W_{m,k}^{e,t}$ is the current class-$k$ row of the decision block associated with modality $m$. Ignoring the numerical $\epsilon$ terms, both $A_{\cdot,k}^{(e)}$ and $D_{\cdot,k}^{e,t}$ sum to one over modalities. Hence, $\sum_{m\in\mathcal M}\rho_{m,k}^{e,t}=M$: CDR redistributes the coefficient mass of the modality-specific counterfactual decision updates without changing its total.

\subsection{Extension to Nonlinear Fusion}
\label{app:theory_nonlinear}

CDR is not restricted to a specific fusion architecture. The encoder-side counterfactual residual transport only requires a differentiable counterfactual pathway and does not rely on a linear fusion operation. Let
$Z_m=\Psi_m(H_1,\ldots,H_M)\in\mathbb{R}^{B\times K}$
denote the logits of the counterfactual prediction associated with modality $m$, where the modality masking operation is included in $\Psi_m$. Let $R_m\in\mathbb{R}^{B\times K}$ denote the composite counterfactual residual constructed from $Z_m$ according to Eq.~\eqref{eq:residual}. The residual transported to the modality representation $H_m$ is
\begin{equation}
	\operatorname{vec}(Q_{H_m})
	=
	\left(
	\frac{\partial\,\operatorname{vec}(Z_m)}
	{\partial\,\operatorname{vec}(H_m)}
	\right)^{\!\top}
	\operatorname{vec}(R_m),
	\label{eq:app_nonlinear_vjp}
\end{equation}
where $\operatorname{vec}(\cdot)$ reshapes a tensor into a vector and $Q_{H_m}$ has the same shape as $H_m$. This operation corresponds to the vector--Jacobian product between the counterfactual logits and the residual. When the fusion module reduces to a linear readout, it reduces to the standard transport form $R_mW_m$.

Although different estimation strategies may be used for different architectures, they share the same objective: quantifying the current modality allocation in the decision process and correcting the mismatch between learned evidence and decision allocation. For concatenation-based fusion, modality responsibility is explicitly represented by separate classifier blocks, and the allocation can be obtained from the corresponding decision parameters. For nonlinear fusion architectures, such as FiLM and BiGated, CDR estimates modality contribution through functional sensitivity, measuring how the prediction changes with respect to modality-specific representations or fusion parameters. Therefore, CDR does not require a unified fusion form; instead, it adapts the decision-allocation estimation according to the available modality-specific pathways.

\section{Additional Experimental Results}
\label{app:additional_results}

We present additional experimental results in greater detail to fully demonstrate the effectiveness of CDR. This section is divided into 7 subsections.

\subsection{Visualization of Training Progress and Modality-Specific Accuracy}

\begin{figure*}[t]
	\centering
	\includegraphics[width=1\textwidth]{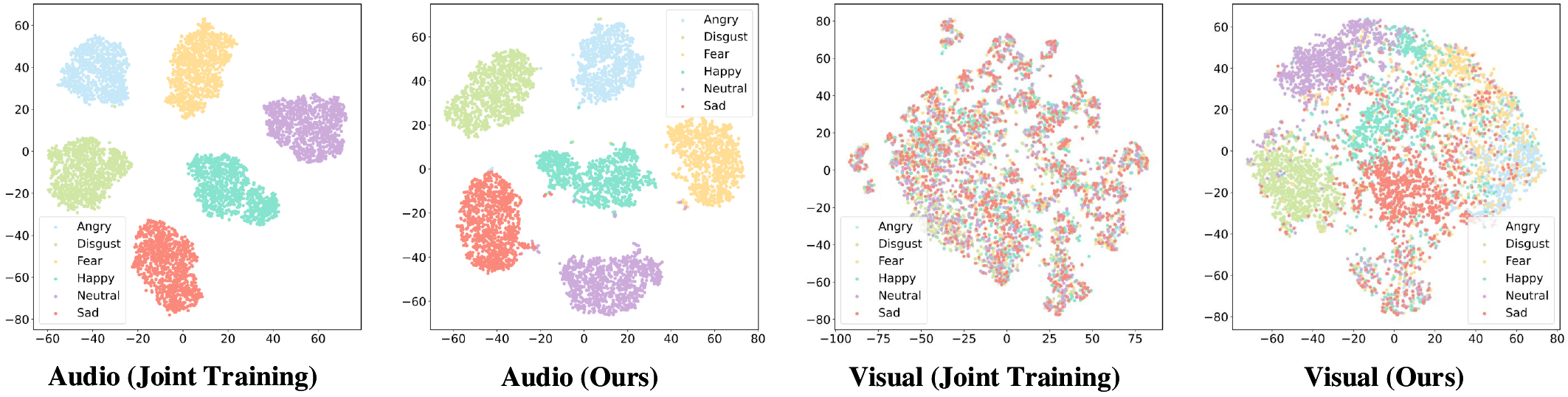}
	\caption{$t$-SNE visualization of audio and visual representations learned
		by joint-training and CDR on CREMA-D. Colors denote the six emotion
		classes.}
	\label{fig:tsne}
\end{figure*}

\begin{figure*}[t]
	\centering
	\includegraphics[width=1\textwidth]{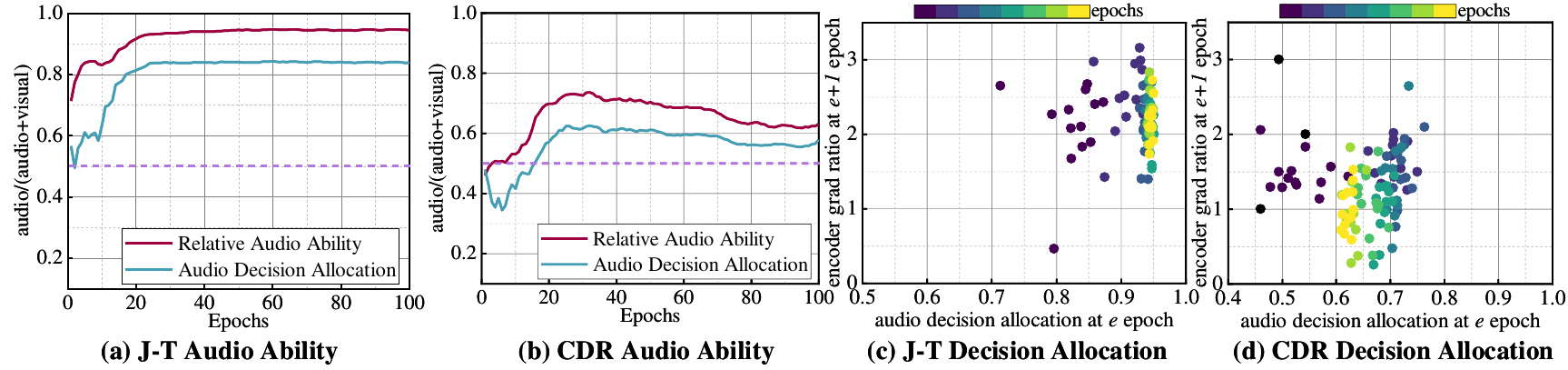}
	\caption{Diagnostic visualizations of audio ability, decision allocation, and
		subsequent encoder supervision on CREMA-D.
		(a,b) Relative audio ability and audio decision allocation under joint
		training and CDR.
		(c,d) Audio decision allocation at epoch $e$ versus the audio-to-visual
		encoder-gradient ratio at epoch $e+1$; color indicates training progress.
		The scatter plots show temporal association and do not by themselves
		establish causality.}
	\label{fig:allocation}
\end{figure*}

Figure \ref{fig:loss}(a) shows that, although CDR results in a more gradual decrease in the loss value during the early epochs, both training methods are effective in converging the model. Their generalization trajectories are markedly different. Under joint training, both the joint prediction and the audio branch converge to moderate performance, whereas the visual branch remains substantially weaker (Fig. \ref{fig:loss}(b)). In contrast, with CDR, the joint prediction improves considerably, accompanied by a pronounced gain in the visual branch while the audio branch exhibits only a modest improvement (Fig. \ref{fig:loss}(c)). This indicates that the improvement in joint prediction arises primarily from strengthening the previously under-optimized visual modality, rather than further increasing reliance on the already dominant audio modality. Since both methods achieve near-zero training loss, the observed difference in validation performance cannot be attributed to optimization failure on the training objective. It is worth noting that, unlike existing methods that sacrifice the performance of the dominant modality to improve that of the weaker modality \cite{OGM,MMCos}, our CDR enhances the model’s focus on the visual modality and optimizes the relevant model branches while maintaining audio capabilities.

\subsection{Visualization of Representation Quality}

The representation visualization in Fig. \ref{fig:tsne} provides a qualitative view of the modality competition. Audio features form class-dependent groups under both joint-training and CDR, consistent with audio being the stronger modality on CREMA-D. In contrast, visual features from joint-training are heavily intermixed across classes. CDR produces visibly more class-structured visual representations. This pattern agrees with the visual-only accuracy in Fig. \ref{fig:loss}.

\subsection{Complementary Evidence for the Diagnostic Study}

\begin{figure*}[t]
	\centering
	\includegraphics[width=1\textwidth]{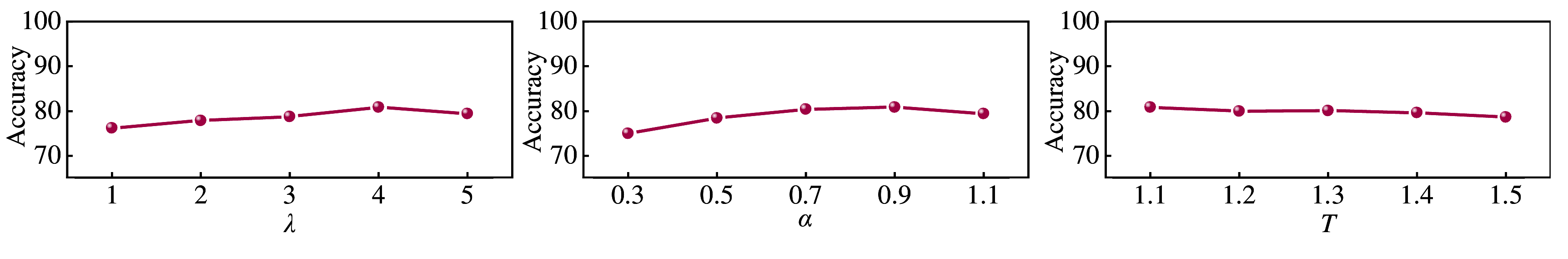}
	\caption{Parameter sensitivity of CDR on CREMA-D. From left to right, we vary the joint-consistency coefficient $\lambda$, the intervention strength $\alpha$, and the temperature $T$, while keeping the remaining settings fixed.}
	\label{fig:canshu}
\end{figure*}

In Section 2, we introduce the imbalance-reinforcing feedback loop through a diagnostic study. Owing to space limitations, the main paper only reports the training dynamics under joint training. Here, we further compare joint-training with CDR to illustrate how the proposed optimization changes the evolution of modality ability, decision allocation, and subsequent encoder supervision. These results are summarized in Fig. \ref{fig:allocation}.

As shown in Fig. \ref{fig:allocation}(a), joint-training rapidly evolves toward an audio-dominant regime, where both the relative modality ability and the decision allocation increasingly favor the audio modality. The corresponding scatter plot in Fig. \ref{fig:allocation}(c) further shows that high audio decision allocation is consistently associated with audio-skewed encoder supervision in the following training epoch. In contrast, CDR prevents the training dynamics from collapsing into this self-reinforcing regime. As training progresses, both the relative modality ability and the decision allocation remain substantially less biased (Fig. \ref{fig:allocation}(b)), and the corresponding encoder supervision also becomes considerably less skewed (Fig. \ref{fig:allocation}(d)). These observations provide complementary evidence that CDR weakens the same direction interaction between the decision state and subsequent encoder supervision, complementing the intervention experiments and ablation studies presented in the main text.

Importantly, CDR does not seek to enforce equal modality contributions. As discussed in ARL \cite{ARL}, different modalities naturally contribute unequally to downstream tasks, making perfectly balanced contributions neither realistic nor desirable. Instead, CDR focuses on preventing these inherent differences from being progressively amplified into optimization bias through the imbalance-reinforcing feedback loop.

\subsection{Parameter Sensitivity}

Figure \ref{fig:canshu} examines the sensitivity of CDR to its three hyperparameters on CREMA-D by varying one parameter at a time. 

The coefficient $\lambda$ controls the joint-consistency component of the counterfactual residual. Performance first improves as this component receives greater emphasis and then decreases slightly when consistency becomes overly dominant. This trend indicates that joint guidance complements the discriminative counterfactual residual, but should not overwhelm it. The coefficient $\alpha$ jointly scales the transported encoder residual and the reallocated decision-layer update. Accuracy improves as the intervention changes from weak to moderate, showing that insufficient intervention cannot adequately alter the imbalance-reinforcing optimization trajectory. A further increase leads to a moderate decline, suggesting that overly aggressive intervention can perturb the joint cross-entropy update. The temperature $T$ exhibits a smoother response: performance remains relatively stable under mild smoothing and gradually decreases when the prediction distributions become excessively softened, which can weaken the class-discriminative structure of the transported residual. Overall, CDR maintains competitive performance within a reasonably broad neighborhood of the adopted configuration.

\subsection{Classwise Decision Allocation}

\begin{figure}[t]
	\centering
	\includegraphics[width=1\columnwidth]{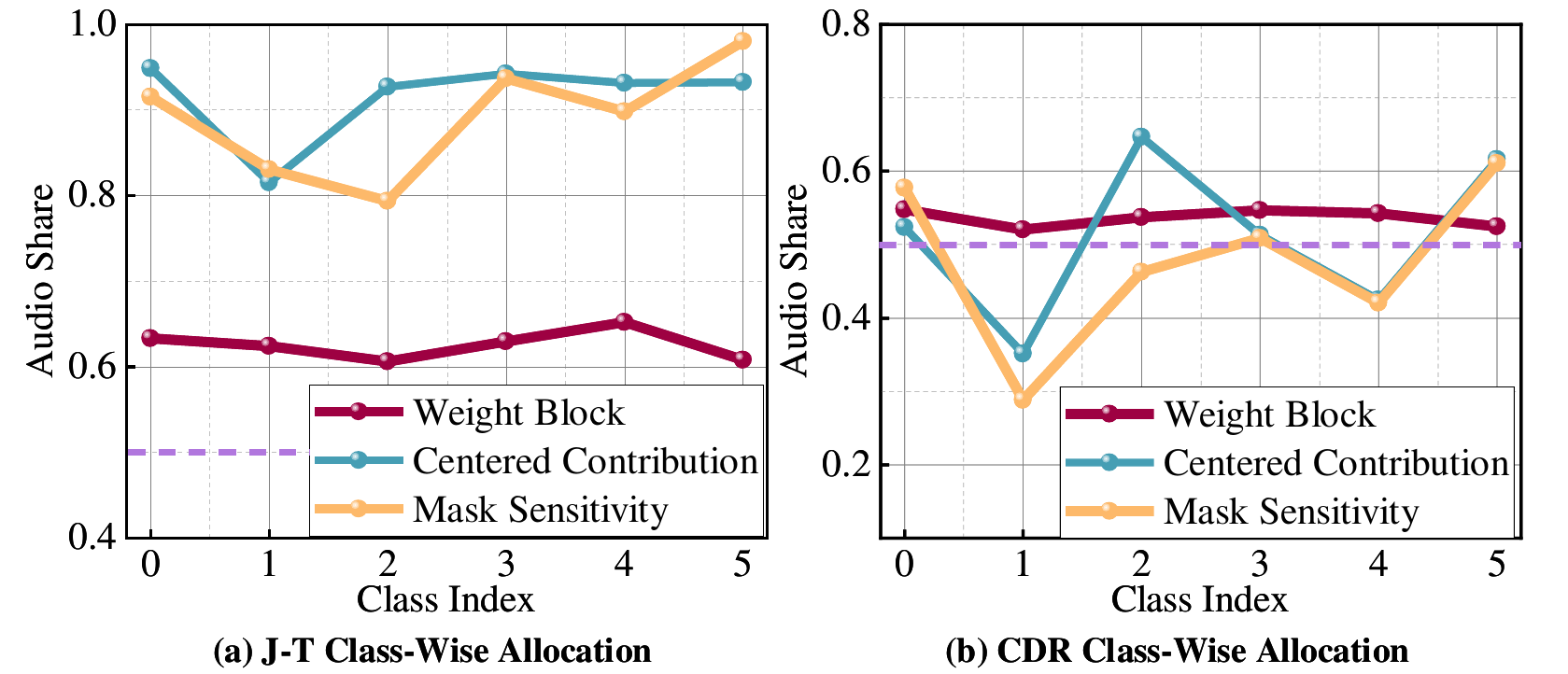}
	\caption{Audio share for each CREMA-D class under
		(a) joint training (J-T) and (b) CDR. \textbf{Weight Block} denotes the normalized
		audio share of the modality-addressable decision-layer blocks. \textbf{Centered
			Contribution} and \textbf{Mask Sensitivity} are feature-dependent reference
		measures. The dashed line marks equal audio--visual allocation.}
	\label{fig:class}
\end{figure}

Figure \ref{fig:class} compares the parameter-side decision allocation with two input-dependent diagnostics on a class-by-class basis. Under joint training, all three measures consistently favor the audio modality across nearly all classes. In particular, the centered logit contribution and mask sensitivity reveal a uniformly strong reliance on audio, indicating that the learned model applies a largely shared audio-dominant decision pattern across semantic classes. In contrast, CDR substantially reduces this systematic audio dominance. The input dependent diagnostics then exhibit clear classwise variation: some classes remain more audio-dependent, whereas others rely more strongly on visual evidence or use the two modalities more comparably. These results suggest that classwise reallocation prevents a global modality preference from dominating all classes, allowing the effective modality reliance to better reflect class-specific evidence.

\subsection{Efficiency}

Our CDR achieves consistent performance improvements with limited additional training overhead. As shown in Table \ref{tab:efficiency}, CDR increases the average training time by only 9.18\% across four fusion architectures. The additional cost mainly comes from counterfactual prediction and residual transport during training. Since CDR introduces no trainable parameters and does not modify the deployed forward path, it leaves the model size and inference-time computation unchanged. Meanwhile, CDR consistently improves accuracy across different fusion architectures, demonstrating its favorable trade-off between effectiveness and efficiency.

\begin{table*}[!t]
	
	\centering
	\begin{tabular}{lccccc}
		\toprule
		\textbf{Method} & \textbf{Concatenation} & \textbf{Summation}
		& \textbf{FiLM} & \textbf{BiGate} & \textbf{Average}\\
		\midrule
		\multicolumn{6}{c}{\textit{Total training time (s)}}\\
		Joint Training & 1496.68 & 1561.56 & 1562.91 & 1580.91 & 1550.52\\
		CDR & 1520.11 & 1667.02 & 1785.28 & 1799.09
		& 1692.88 (+9.18\%)\\
		\midrule
		\multicolumn{6}{c}{\textit{Test accuracy (\%)}}\\
		Joint Training & 62.90 & 61.69 & 64.11 & 65.32 & 63.51\\
		CDR & 80.78 & 79.30 & 73.52 & 74.73
		& \textbf{77.08} (\textbf{+21.37\%})\\
		\bottomrule
	\end{tabular}
	\caption{Total training time and test accuracy on CREMA-D across four fusion architectures. Training time refers to the actual duration of the entire training process, measured in seconds. The percentages in parentheses indicate the relative change from the average.	\label{tab:efficiency}}
\end{table*}

\subsection{Robustness to Noise and Missing Modality}
Real-world multimodal inputs may be corrupted or unavailable at training and inference time. We therefore evaluate SOTA methods on CREMA-D under two forms. For modality corruption, Gaussian white noise is injected into audio at different signal-to-noise ratios, while Gaussian noise with different variances is added to visual inputs. For modality incompleteness, the indicated modality is randomly removed at increasing rates. Table \ref{tab:ganrao} reports the results.

\begin{table*}[!t]
	
	\centering
	\setlength{\tabcolsep}{1.8mm}{ 
		\begin{tabular}{l|cccc|cccc|c}
			\hline
			\multirow{3}{*}{Method} & \multicolumn{9}{c}{\textit{Noisy }(train + test)} \\
			\cline{2-10}
			&\multicolumn{4}{c|}{\textit{\textbf{Audio}}}&\multicolumn{4}{c|}{\textit{\textbf{Visual}}}&\multirow{2}{*}{\textit{Clean}} \\
			&SNR = 10 &SNR = -2&SNR = -10&Average&$\sigma^2$ = 0.01&$\sigma^2$ = 0.1&$\sigma^2$ = 1&Average& \\
			\hline
			Joint-Training&54.70&56.18&47.18&52.69&62.10&62.23&60.75&61.69&62.90\\
			OGM-GE&64.92&60.62&55.51&60.35&69.22&67.61&62.37&66.40&69.35\\
			DGL&\textbf{\textit{72.85}}&\textbf{\textit{71.91}}&\textbf{\textit{63.17}}&\textbf{\textit{69.31}}&\textbf{\textit{75.94}}&\textbf{\textit{75.81}}&\textbf{\textit{67.61}}&\textbf{\textit{73.12}}&\textbf{\textit{76.08}}\\
			ARL&72.72&70.30&62.63&68.55&75.12&74.19&67.06&72.12&75.12\\
			CDR (Ours)&\textbf{76.88}&\textbf{78.09}&\textbf{71.24}&\textbf{75.40}&\textbf{80.38}&\textbf{80.24}&\textbf{71.10}&\textbf{77.24}&\textbf{80.78}\\
			\hline
			\multirow{3}{*}{Method}	& \multicolumn{9}{c}{\textit{Incomplete Modalities} (test)} \\
			\cline{2-10}
			&\multicolumn{4}{c|}{\textit{\textbf{Audio}}}&\multicolumn{4}{c|}{\textit{\textbf{Visual}}}&\multirow{2}{*}{\textit{Complete}} \\
			&rate = 0.3&rate = 0.6&rate = 0.9&Average&rate = 0.3&rate = 0.6&rate = 0.9&Average& \\
			\hline	
			Joint-Training&49.60&37.23&25.40&37.41&61.02&60.35&57.93&59.77&62.90\\
			OGM-GE&55.65&43.82&31.99&43.82&61.96&53.76&46.10&53.94&69.35\\
			DGL&74.46&\textbf{73.92}&\textbf{72.72}&\textbf{\textit{73.70}}&\textbf{\textit{70.97}}&66.26&62.23&66.49&\textbf{\textit{76.08}}\\
			ARL&72.45&71.64&71.37&71.82&\textbf{\textit{70.97}}&\textbf{\textit{66.94}}&\textbf{63.84}&\textbf{\textit{67.25}}&75.12\\
			CDR (Ours)&\textbf{77.15}&\textbf{\textit{73.79}}&\textbf{\textit{72.04}}&\textbf{74.33}&\textbf{74.33}&\textbf{68.95}&\textbf{\textit{63.71}}&\textbf{69.00}&\textbf{80.78}\\
			\hline	
		\end{tabular}
	}
	\caption{Robustness on CREMA-D under noisy and modality missing scenarios. In the upper panel, Gaussian noise is added to the indicated modality during both training and testing. Audio corruption is controlled by the signal-to-noise ratio (SNR), while visual corruption is controlled by the Gaussian variance $\sigma^2$. In the lower panel, models are trained with complete modalities and evaluated with randomly removed modalities at different missing rates.		\label{tab:ganrao}}
\end{table*}

\textbf{Robustness to modality corruption.} CDR achieves the best average performance under both audio and visual corruption levels, demonstrating strong robustness to persistent input degradation. Compared with joint training, CDR preserves more reliable performance when the dominant modality is corrupted. This is because joint training tends to accumulate modality-biased decision allocation, causing the model to rely excessively on the dominant modality. In contrast, CDR maintains stronger complementary modality representations by jointly correcting encoder supervision and decision allocation. The robustness is nevertheless modality-dependent, reflecting the inherent information distribution of CREMA-D rather than a failure of CDR. CDR does not enforce equal modality reliance; instead, it prevents optimization from amplifying modality dominance beyond the evidence supported by the data.

\textbf{Robustness to incomplete modalities.} When modalities are removed during inference, CDR consistently achieves the best average performance. Since all models are trained with complete multimodal inputs, this setting evaluates whether the learned representations remain useful when one modality becomes unavailable. The improvements, especially under dominant-modality absence, indicate that CDR prevents weak modalities from being suppressed during training and enables them to provide effective fallback information.

Taken together, the two evaluations show that jointly preserving modality-specific learning and correcting decision allocation improves resistance to both noisy and incomplete inputs. The gains arise from maintaining usable complementary representations and preventing the decision layer from converting an early modality advantage into an irreversible dependency.

\section{Supplementary Details}
\subsection{Datasets}

We conduct experiments on six multimodal benchmarks: CREMA-D \cite{CREMAD}, AVE \cite{AVE}, Kinetics-Sounds (KS) \cite{KS}, UCF-101 \cite{UCF101}, UPMC Food-101 \cite{food}, and CMU-MOSI \cite{MOSI}. These datasets cover a wide range of multimodal learning scenarios, including audio-visual, image-text, RGB-optical flow, and audio-visual-text settings. They also include both bimodal cases and scenarios involving more than two modalities, as well as datasets of different scales. In this paper, we follow the standard data splitting, processing, augmentation, and experimental protocols adopted in previous works \cite{OGM,OPM,ARL,DGL,DR,Reconboost}.

\textbf{CREMA-D} \cite{CREMAD} is an audio-visual emotion recognition dataset with 7,442 video clips, each lasting approximately 2--3 seconds. It contains six emotion categories: angry, happy, sad, neutral, disgust, and fear. We follow the frame sampling method used in \cite{ARL,DGL} and randomly select a frame as the visual modality input.

\textbf{AVE} \cite{AVE} is an audio-visual event localization dataset containing 4,143 10-second videos from 28 event categories. Following \cite{OPM}, we construct a multimodal classification dataset by extracting video frames from event-localized segments and aligning them with the corresponding audio segments.

\textbf{Kinetics-Sounds (KS)} \cite{KS} is an audio-visual action recognition dataset derived from Kinetics. It contains around 19K 10-second video clips, including 15K clips for training, 1.9K for validation, and 1.9K for testing \cite{KS}. We use configurations across 33 classes \cite{ARL,DGL}.

\textbf{UCF-101} \cite{UCF101} is a standard action recognition dataset with 13,320 video clips from 101 action classes. We construct a two-modality setting with RGB frames and optical flow. Specifically, we use MMAction2 to sample videos at 25 FPS and extract RGB frames together with horizontal and vertical optical flow fields. The data split follows \cite{ARL,DR,DGL}.

\textbf{UPMC Food-101} \cite{food} is an image-text benchmark for food recognition, containing 90,702 image-text pairs from 101 food categories. In this paper, we follow the official split \cite{food}.

\textbf{CMU-MOSI} \cite{MOSI} is a widely used multimodal sentiment analysis dataset consisting of audio, visual, and textual modalities. It contains 2,199 utterance-level segments from 93 monologue videos. Each segment is annotated with a sentiment score ranging from -3, indicating strongly negative sentiment, to 3, indicating strongly positive sentiment. Following \cite{MOSI}, we adopt the three-class setting with positive, negative, and neutral labels. This dataset is used to examine the generalization ability of our method in scenarios involving more than two modalities.

\subsection{Experiment Settings}

For CREMA-D, AVE, KS, UCF-101, FOOD-101, and CMU-MOSI, the hyperparameters $\alpha$ are set to 0.9, 0.5, 0.9, 0.9, 0.5, and 0.5, respectively. The temperature parameter $T$ is set to 1.1, 1.5, 1.5, 1.3, 1.1, and 1.1, while the consistency weight $\lambda$ is set to 4, 2, 4, 1, 1, and 1, respectively. Since FOOD-101 employs a Transformer-based visual backbone, the initial learning rate is reduced to 0.001. The same adjustment is applied to all comparison methods to ensure a fair comparison. For CREMA-D, AVE, KS, and CMU-MOSI, both the audio and visual encoders are trained from scratch without pre-trained initialization. For the remaining datasets, all visual encoders are initialized with ImageNet pre-trained weights.

\subsection{Definitions of Diagnostic Study Measures}
\label{app:diagnostic-measures}

We present the definitions and calculation methods for the statistics used in the diagnostic experiments described in Section 2 and Appendix C. Let $a$ and $v$ denote the audio and visual modalities, respectively. For sample $i$, the shared decision layer produces the joint and zero-masked logits
\begin{equation}
	\begin{aligned}
		z_i&=\phi([h_i^a;h_i^v]),&
		z_i^a&=\phi([h_i^a;0]),&
		z_i^v&=\phi([0;h_i^v]),
	\end{aligned}
\end{equation}
with corresponding probabilities \(p_i=\operatorname{softmax}(z_i)\), \(p_i^a=\operatorname{softmax}(z_i^a)\), and \(p_i^v=\operatorname{softmax}(z_i^v)\). These zero-masked predictions retain the shared decision layer and are therefore counterfactual diagnostics rather than independently trained unimodal decision layers. Unless otherwise stated, classwise quantities are macro-averaged over the classes represented in the evaluation set.

\paragraph{Modality Ability in Fig.~\ref{f1}a.} The "ability" is shorthand for the true-label probability retained under modality masking. Specifically, the modality ability curve is computed from the true-class probability retained by each zero-masked counterfactual prediction. For class \(k\), let \(\mathcal I_k=\{i:y_i=k\}\) and \(n_k=|\mathcal I_k|\). The counterfactual true-class evidence of modality \(m\in\{a,v\}\) is
\begin{equation}
	q_{m,k}=\frac{1}{n_k}\sum_{i\in\mathcal I_k}(p_i^m)_k .
\end{equation}
The modality-level curves report \(Q_m=|\mathcal K|^{-1}\sum_{k\in\mathcal K}q_{m,k}\), where \(\mathcal K=\{k:n_k>0\}\).

\paragraph{Relative Audio Ability in Fig.~\ref{f1}b.}
The relative audio ability normalizes the audio and visual true-class evidence within each class:
\begin{equation}
	A_{a,k}=\frac{q_{a,k}}{q_{a,k}+q_{v,k}+\epsilon},
	\qquad
	\bar A_a=\frac{1}{|\mathcal K|}\sum_{k\in\mathcal K}A_{a,k}.
\end{equation}

\paragraph{Audio Decision Allocation in Fig.~\ref{f1}b.}
The audio decision allocation is the audio share of the input-conditioned class-logit contribution. Writing the linear decision layer as \(W=[W_a,W_v]\), let \(w_{m,k}\) be the row associated with class \(k\) and modality \(m\). We first center each representation using the mean over the entire diagnostic set, \(\widetilde h_i^m=h_i^m-\bar h^m\), and define the mean absolute class-logit contribution
\begin{equation}
	C_{m,k}=\frac{1}{n_k}\sum_{i\in\mathcal I_k}
	\left|w_{m,k}^{\top}\widetilde h_i^m\right|.
\end{equation}
The resulting audio decision allocation is
\begin{equation}
	D^{\mathrm{ctr}}_{a,k}
	=\frac{C_{a,k}}{C_{a,k}+C_{v,k}+\epsilon},
	~~~
	\bar D^{\mathrm{ctr}}_a
	=\frac{1}{|\mathcal K|}\sum_{k\in\mathcal K}D^{\mathrm{ctr}}_{a,k}.
\end{equation}
Centering removes the contribution of the dataset-level feature mean, while the absolute value prevents contributions with opposite signs from canceling. This statistic is an input-conditioned proxy for how strongly the current decision layer uses each modality.

\paragraph{Evidence-Allocation Mismatch in Fig.~\ref{f1}d.}
The evidence-allocation mismatch is the class-averaged absolute difference between relative audio ability and audio decision allocation.
\begin{equation}
	M_{\mathrm{abs}}=\frac{1}{|\mathcal K|}\sum_{k\in\mathcal K}
	\left|A_{a,k}-D^{\mathrm{ctr}}_{a,k}\right|.
\end{equation}
A larger value indicates a larger discrepancy between the counterfactual true-class evidence retained by a modality and its input-conditioned share of the class logit.

\paragraph{Encoder-Gradient Ratio in Fig.~\ref{f1}c.}
The encoder-gradient ratio measures the relative gradient energy returned to the audio and visual encoders. For probe minibatch \(b\), we aggregates the squared gradient norms over all probe minibatches and encoder parameters before taking the square root:
\begin{equation}
	\begin{aligned}
		G_m^{(e)}
		&=\left[
		\sum_{b}\sum_{\theta\in\theta_m}
		\left\|\nabla_{\theta}\mathcal L_b^{(e)}\right\|_F^2
		\right]^{1/2},\\
		R_{\mathrm{enc}}^{(e)}
		&=\log\frac{G_a^{(e)}+\epsilon}{G_v^{(e)}+\epsilon}.
	\end{aligned}
\end{equation}
Positive \(R_{\mathrm{enc}}\) denotes greater gradient energy at the audio encoder, and negative values denote greater gradient energy at the visual encoder. The feature-gradient diagnostic is computed analogously by replacing the parameter gradients with \(\nabla_{H_m}\mathcal L_b\). The scatter plot pairs the allocation measured after epoch \(e\), \(\bar D^{\mathrm{ctr},(e)}_a\), with the encoder-gradient ratio measured after epoch \(e+1\), \(R_{\mathrm{enc}}^{(e+1)}\). This lagged plot tests the temporal association predicted by the feedback interpretation.

\paragraph{Weight Block in Fig.~\ref{fig:class}.}
The Weight Block curve is a parameter-only proxy for audio decision allocation. The measure is:
\begin{equation}
	D^{(1)}_{a,k}
	=\frac{\|w_{a,k}\|_1}
	{\|w_{a,k}\|_1+\|w_{v,k}\|_1+\epsilon}.
\end{equation}

\paragraph{Centered Contribution in Fig.~\ref{fig:class}.}
The Centered Contribution curve is \(D^{\mathrm{ctr}}_{a,k}\) defined above, computed on the complete test split for each class. Unlike Weight Block, it depends jointly on the learned decision-layer weights and the observed modality representations.

\paragraph{Mask Sensitivity in Fig.~\ref{fig:class}.}
The Mask Sensitivity curve measures how much the joint prediction changes when each modality is removed. We use
\begin{equation}
	\begin{aligned}
		S_{a,k}^{\mathrm{raw}}
		&=\frac{1}{n_k}\sum_{i\in\mathcal I_k}
		\operatorname{KL}\!\left(p_i\,\|\,p_i^v\right),\\
		S_{v,k}^{\mathrm{raw}}
		&=\frac{1}{n_k}\sum_{i\in\mathcal I_k}
		\operatorname{KL}\!\left(p_i\,\|\,p_i^a\right).
	\end{aligned}
\end{equation}
where \(S_{a,k}^{\mathrm{raw}}\) measures sensitivity to removing audio because \(p_i^v\) retains only the visual representation; \(S_{v,k}^{\mathrm{raw}}\) is defined symmetrically. The normalized audio share in Fig.~\ref{fig:class} is
\begin{equation}
	S_{a,k}
	=\frac{S_{a,k}^{\mathrm{raw}}}
	{S_{a,k}^{\mathrm{raw}}+S_{v,k}^{\mathrm{raw}}+\epsilon}.
\end{equation}

\subsection{Discussion and Limitations}
\label{app:discussion}

The ablation results reveal that the benefit of EE depends on the stability of online evidence estimation. On datasets such as CREMA-D, where most classes are sufficiently represented within individual mini-batches, online evidence can already provide reliable guidance. In this case, the additional temporal delay introduced by epoch-level accumulation may slightly limit the benefit of EE. In contrast, EE provides larger gains on datasets with broader label spaces, such as AVE, where classwise evidence varies more substantially across optimization steps. These observations suggest that EE should be regarded as an adaptive stabilization strategy rather than an indispensable component of CDR. Its effectiveness depends on the trade-off between evidence reliability and update responsiveness: historical aggregation is beneficial when current observations are insufficient, whereas online estimation may be preferable when class coverage is already adequate. The reliability and delay of epoch-level evidence estimation are further analyzed in Appendix B.3.

The primary limitation of CDR lies in the evidence estimation strategy adopted by EE. By freezing classwise evidence for one epoch, EE effectively reduces estimation variance but inevitably introduces temporal delay. When modality representations evolve rapidly, particularly during the early stage of training, the stored evidence may no longer accurately reflect the current decision state. Designing adaptive evidence estimators that balance stability and responsiveness remains an important direction for future work.

\end{document}